\documentclass[10pt,twocolumn,a4paper]{article}

\usepackage[utf8]{inputenc}
\usepackage[T1]{fontenc}
\usepackage{lmodern}
\usepackage[english]{babel}
\usepackage[a4paper,top=20mm,bottom=22mm,left=16mm,right=16mm,columnsep=7mm]{geometry}
\usepackage{amsmath,amssymb}
\usepackage{booktabs}
\usepackage{tabularx}
\usepackage{graphicx}
\usepackage{xcolor}
\usepackage{pgfplots}
\pgfplotsset{compat=1.18}
\usepackage{caption}
\usepackage{microtype}
\usepackage{hyperref}
\definecolor{linkblue}{RGB}{18,69,128}
\definecolor{general}{HTML}{2A78D6}
\definecolor{ocr}{HTML}{EB6834}
\definecolor{ink}{HTML}{1F1F1E}
\definecolor{inksoft}{HTML}{52514E}
\definecolor{gridgray}{HTML}{E4E3DE}

\hypersetup{
  colorlinks=true, linkcolor=linkblue, citecolor=linkblue, urlcolor=linkblue,
  pdftitle={MoganOCR-TR and TurkishOCR-Bench: A Vision-Language OCR Model and a Page-Level Benchmark for Turkish Document Parsing},
  pdfauthor={Furkan Yilmaz, Habibe Aleyna Tasdemir, Muhammed Faruk Gozay}
}

\makeatletter
\renewcommand\section{\@startsection{section}{1}{\z@}%
  {-3.0ex \@plus -0.8ex \@minus -.2ex}{1.3ex \@plus .2ex}{\normalfont\large\bfseries\raggedright}}
\renewcommand\subsection{\@startsection{subsection}{2}{\z@}%
  {-2.4ex \@plus -0.6ex \@minus -.2ex}{0.9ex \@plus .2ex}{\normalfont\normalsize\bfseries\raggedright}}
\renewcommand\paragraph{\@startsection{paragraph}{4}{\z@}%
  {1.6ex \@plus .5ex \@minus .2ex}{-0.8em}{\normalfont\normalsize\bfseries}}
\makeatother

\newcommand{\TextTR}{\mathrm{Text}_{\mathrm{TR}}}
\newcommand{\Ttr}{Text\textsubscript{TR}}

\title{\vspace{-8mm}{\Large\bfseries MoganOCR-TR and TurkishOCR-Bench:\\
A Vision-Language OCR Model and a Page-Level Benchmark\\
for Turkish Document Parsing\par}}
\author{
Furkan Y{\i}lmaz\\
\texttt{furkanyl509@gmail.com}
\and
Habibe Aleyna Ta\c{s}demir\\
\texttt{aleynattasdemir@gmail.com}
\and
Muhammed Faruk G\"{o}zay\\
\texttt{gozayfaruk@gmail.com}
}
\date{}

\begin{document}

\twocolumn[{\begin{@twocolumnfalse}
\maketitle
\vspace{-10mm}
\begin{abstract}
\noindent
Open OCR models are trained mostly on English and Chinese documents, and the small ones make many errors on Turkish letters, handwriting and degraded scans. Metrics based on edit distance average these errors out. On a page of 2,000 characters, 32 wrong characters lower the score by only 1.6 points. In our data, about 41 percent of the errors on Turkish characters turn one valid word into another, which a spell checker does not catch. We present a model and a benchmark for Turkish document OCR. MoganOCR-TR is a 2B-parameter vision-language model that converts a page image into Markdown with HTML tables and LaTeX formulas. It was obtained by fine-tuning all weights of Qwen3.5-2B on 357,763 samples, 77 percent of them Turkish. TurkishOCR-Bench contains 488 difficult pages from 368 documents in 10 categories, with transcriptions checked word by word by three annotators. The benchmark score is the mean of a text, a table and a formula component. The text component combines the pass rate of automatic unit tests with an estimate of how much correction a page needs. We evaluate 18 models. GPT-6.1 Sol has the highest score (96.2). MoganOCR-TR scores 89.9, compared with 51.0 for its base model, and ranks fourth overall and second on text. Model weights, page images, unit tests and all model outputs are publicly available.
\end{abstract}
\vspace{5mm}
\end{@twocolumnfalse}}]

\section{Introduction}

Vision-language models (VLMs) can convert a page image directly into structured text, and this conversion is now a common step in building pre-training corpora and in extracting information from documents \cite{ouyang2025omnidocbench,poznanski2025olmocr}. Most open OCR models and benchmarks were developed for English and Chinese \cite{ouyang2025omnidocbench,yilmaz2026ocrturk}. On Turkish documents, open models with a few billion parameters have difficulty with Turkish letters, handwriting and degraded scans. Closed commercial models read Turkish more accurately, but access restrictions and inference cost limit their use on large local collections.

The standard text metric understates the problem. Consider a dense page of 2,000 characters on which a model makes 30 errors on Turkish letters (\textit{ı/i}, \textit{ş/s}, \textit{ğ/g}, \textit{â/a}) and writes two decimal commas as points. The score based on normalized edit distance, $1-\mathrm{NED}$, is still 0.984, although the page has to be proofread before it can be used in legal, financial or scientific work. Many of these errors are also hard to find afterwards, because a dot or a circumflex can be the only difference between two Turkish words, as in \textit{sınır} and \textit{sinir} or \textit{kar} and \textit{kâr}. In our evaluation data, about 41\% of the errors on Turkish characters produce another valid word, which a spell checker accepts.

Differences in notation distort the scores as well. A model may write the same formula as \texttt{\$O\_2\$} or \texttt{O<sub>2</sub>}, and the same table in Markdown or HTML. If the outputs are compared as strings, a model that read the page correctly loses points for its markup.

In this paper we present a model and a benchmark for Turkish document OCR. MoganOCR-TR is a 2B-parameter VLM that reads a page image and writes its content as Markdown in reading order. We fine-tuned all weights of Qwen3.5-2B \cite{qwen2026qwen35}, including the vision encoder, on 357,763 samples, 77\% of which are Turkish. TurkishOCR-Bench consists of 488 pages from 368 documents. The pages were selected because current models find them difficult, and three annotators checked every transcription against the image word by word. The benchmark normalizes notation before scoring, runs 115,116 automatic unit tests that target Turkish letters, numbers and rare words among other things, and estimates how much manual correction each page needs.

We evaluate 18 models on the benchmark. GPT-6.1 Sol has the highest score, 96.2. MoganOCR-TR scores 89.9, compared with 51.0 for its base model, which places it fourth overall and second on the text component. We also find that a reasonable overall score can go together with weak Turkish text. Nemotron 3.5 Super VL, for instance, reaches 72.2 overall and 85.4 on tables but only 38.7 on text.

\section{Related Work}

\paragraph{OCR with VLMs.} olmOCR \cite{poznanski2025olmocr,poznanski2025olmocr2} showed that a small open VLM can approach commercial systems when it is fine-tuned on several hundred thousand pages labeled from the PDF text layer and by a larger model. dots.ocr \cite{dotsocr2025}, DeepSeek-OCR 2 \cite{deepseekocr2}, PaddleOCR-VL \cite{cui2025paddleocrvl,paddleocrvl16} and GLM-OCR \cite{glmocr2026} are further specialist models of this kind. Their training data consists mainly of printed English and Chinese documents, and their accuracy drops on Turkish letters and Turkish handwriting. We follow the same approach for Turkish, with labels from repaired PDF text layers, Docling tables and several VLM readers.

\paragraph{Benchmarks.} OmniDocBench \cite{ouyang2025omnidocbench} evaluates full-page parsing of English and Chinese documents with $1-\mathrm{NED}$ for text, TEDS for tables and CDM for block formulas. olmOCR-Bench \cite{poznanski2025olmocr,poznanski2025olmocr2} uses pass/fail unit tests instead, which reduces the influence of notation. For Turkish, OCRTurk \cite{yilmaz2026ocrturk} compared seven models on 180 documents (articles, theses, slides and general texts) and analyzed errors on Turkish characters. Its text score is mainly based on edit distance, and it does not include handwriting, receipts or old Official Gazette scans. We adapt the unit-test approach to Turkish and combine it with a page-level measure of usability.

\paragraph{Metrics.} TEDS \cite{zhong2020image} is the standard tree edit distance for tables. CDM \cite{wang2025cdm} renders two formulas and matches their characters in the image, so different \LaTeX{} spellings of the same formula count as equal. For text we borrow from two other fields. The error severities come from MQM \cite{lommel2014mqm,freitag2021experts}, which is used to evaluate machine translation, and the exponential decay comes from the IQX hypothesis \cite{fiedler2010generic}, which models how perceived quality falls as disturbances increase.

\section{MoganOCR-TR}

\subsection{Task and output format}

The model takes one page image and writes the content of the page in reading order. Running text, headings and lists are written in Markdown with one line per paragraph, and words split at a line end are joined. Tables are written in HTML, using \texttt{rowspan} and \texttt{colspan} for merged cells. Formulas are written in \LaTeX{}, with \texttt{\$} for inline and \texttt{\$\$} for block formulas, and page headers and footers are placed in \texttt{<header>} and \texttt{<footer>} tags. All visible text is transcribed, including page numbers, footnotes and watermarks, and spelling errors in handwriting are kept.

There is one fixed prompt, ``Sayfayı markdown olarak yaz.'' (``Write the page as markdown.''). Decoding is greedy with at most 8,000 tokens, and reasoning mode is disabled.

\subsection{Training data}

Table~\ref{tab:data} summarizes the training set. All categories are mixed in a single training stage.

\begin{table}[t]
\centering
\caption{Training data of MoganOCR-TR. Of the 357,763 samples, 77\% are Turkish.}
\label{tab:data}
\small
\begin{tabularx}{\linewidth}{@{}l r >{\raggedright\arraybackslash}X@{}}
\toprule
Category & Samples & Label source \\
\midrule
Printed Turkish & 181,369 & PDF text and Docling; Gemini; GPT-6 Luna \\
Tables & 45,000 & PDF text and Docling; public datasets \\
Handwriting & 43,788 & VLM readings; rendered text; IAM \\
English documents & 31,000 & olmOCR data \\
Formulas & 30,000 & Source \LaTeX{} \\
Business documents & 16,606 & Template text (synthetic) \\
Scene text & 10,000 & Gemma-4-31B and PP-OCRv5 \\
\midrule
Total & 357,763 & \\
\bottomrule
\end{tabularx}
\end{table}

\paragraph{Printed Turkish documents.} The largest source is 120,000 pages from born-digital Turkish graduate theses. The text is taken from the PDF text layer, where we repair broken font encodings that map Turkish letters to wrong characters or draw diacritics separately. Table structure is extracted with Docling \cite{auer2024docling,nassar2022tableformer}, and the cell text is taken from the PDF. Formula regions are cropped, converted to \LaTeX{} with Qwen3.8-flash-next and validated with KaTeX. A page is rejected if it contains undecodable characters, split words, words that differ between page and label, lost subscripts or superscripts, wrongly resolved merged cells, or formulas that do not compile. We keep all accepted pages that contain formulas or tables and sample the rest at random from plain-text pages.

The PDF text layer stores every visual line separately. A model trained on such lines learns to copy line breaks and end-of-line hyphens, so we convert the targets to paragraphs. Word frequencies in the corpus decide whether a hyphen at a line end belongs to the word.

We also use 60,000 pages from Turkish social science books in the public domain, labeled with Gemini, and 1,369 scanned pages from old official publications, labeled with GPT-6 Luna at 288~dpi. In a pilot at 144~dpi, about 20\% of the cells in rotated tables were misread, while we found no errors in the 48 cells examined at 288~dpi.

\paragraph{Tables.} We crop 25,000 Turkish tables from thesis pages that are not used as full pages. A crop is accepted only if the recognized grid matches exactly one table, the word counts of its cells agree with the PDF layer, and it contains no formulas. A further 20,000 tables come from FinTabNet \cite{zheng2021gte}, PubTabNet \cite{zhong2020image} and SynthTabNet \cite{nassar2022tableformer}. We convert them to the same HTML format, remove tables that are mostly empty, and apply scan degradation to 26\% of them.

\paragraph{Handwriting.} The real data consists of 8,394 pages of Turkish lecture notes and notebooks. Because this source is small, each page appears twice in the mixture. The pages are labeled with DeepSeek-v4.1-flash, the most accurate reader in a 12-page comparison in which dots.ocr and DeepSeek-OCR 2 produced no usable output. Pages with formulas or tables are read again by a closed general VLM, and truncated, looping, foreign-language and illegible outputs are removed. To this we add 25,000 synthetic notebook pages, rendered from real Turkish texts in 87 handwriting fonts with varying paper, pen and scan effects, and 2,000 English samples from IAM \cite{marti2002iam}.

\paragraph{Other sources.} The English pages are selected from the olmOCR data \cite{poznanski2025olmocr}, with a preference for pages with formulas and tables. The formula samples are 20,000 printed formulas from im2latex-100k \cite{deng2017im2latex} and 10,000 handwritten formulas from MathWriting \cite{gervais2024mathwriting}. Business documents (invoices, receipts, forms, petitions and menus) are generated from templates with fictitious content and rendered as scans or phone photos. Scene text images come from openly licensed photographs. Gemma-4-31B reads their text, and PP-OCRv5 \cite{cui2025paddleocr3} locates and verifies the lines. We do not use the readings of PP-OCRv5 itself because it makes systematic errors on \textit{ı}, \textit{İ}, \textit{ğ} and \textit{ş}.

\paragraph{Cleaning.} All targets are normalized to Unicode NFC, ligatures are expanded, and soft hyphens and non-breaking spaces are removed. Targets that repeat a line ten or more times are dropped so that the model does not learn to loop. We checked the training set for overlap with the evaluation sets, including TurkishOCR-Bench, and found none.

\subsection{Training}

Qwen3.5-2B consists of a vision encoder, a projection layer and a decoder with 24 layers, of which 18 use Gated DeltaNet linear attention \cite{yang2025gated} and 6 use full attention. We keep its tokenizer and update all weights.

We train for one epoch, which is 2,787 steps with an effective batch of 128 pages. The optimizer is AdamW with a learning rate of $10^{-5}$, 3\% warm-up and cosine decay. The loss is computed on target tokens only and normalized by their number in each step. The vision encoder is frozen for the first 300 steps and then trained at 0.2 times the learning rate of the decoder, because large gradients early in training could damage the pre-trained visual features. Sequences are limited to 8,192 tokens, and training images are downscaled to about 1M pixels, or about 1,000 visual tokens. Weights and optimizer state are kept in fp32 and computations run in bf16. We use FlashAttention-2 \cite{dao2024flashattention2} for the full-attention layers and the vision encoder, and FlashQLA kernels for the linear-attention layers.

Training took 18.2 hours on a single NVIDIA RTX PRO 6000 (96~GB), and memory use peaked at 74.5~GB. The training loss decreased from 0.172 at step 10 to an average of 0.038 over the last 100 steps. The loss on held-out subsets, measured at steps 200, 1,000 and 2,000, also decreased steadily.

At inference we raise the limit on image size to 4,194,304 pixels, so that an A4 page (1654$\times$2339 pixels) is not downscaled. Section~\ref{sec:resolution} reports the effect of this choice.

\section{TurkishOCR-Bench}

\subsection{Pages}

The benchmark contains 488 pages from 368 documents in ten categories (Table~\ref{tab:pages}). In a preliminary analysis of a larger pool, current models obtained high and very similar scores on cleanly typeset pages. We therefore selected the benchmark pages from those on which the evaluated models struggled most, with a quota for each category and at most two pages per document. The scores describe difficult pages and should not be read as the accuracy on an average Turkish document.

\begin{table}[t]
\centering
\caption{Categories of TurkishOCR-Bench (368 documents).}
\label{tab:pages}
\footnotesize
\begin{tabular}{@{}l r l@{}}
\toprule
Category & Pages & Content \\
\midrule
Academic articles & 60 & Social sciences, humanities \\
Table-heavy articles & 60 & Tables with merged cells \\
Formula-heavy articles & 60 & Science and engineering \\
Old scanned publications & 59 & Journals, books, archives \\
Open-access books & 50 & Old spelling, footnotes \\
Receipts, invoices, forms & 50 & Synthetic photos and scans \\
Handwritten notes & 50 & Photos of lecture notes \\
Official Gazette, recent & 35 & Born-digital issues \\
Presentation slides & 35 & Slides with much text \\
Official Gazette, old & 29 & Stained, degraded scans \\
\midrule
Total & 488 & \\
\bottomrule
\end{tabular}
\end{table}

The articles come from openly licensed Turkish journals on DergiPark and DOAJ, the books from university and open-access publishers, the slides from Zenodo, and the Official Gazette pages from its archive. Receipts, invoices and forms are synthetic to avoid personal data, and Gazette notices and decisions that contain personal data were excluded. The license of each source is recorded in the page metadata, except for some open-archive, handwritten and synthetic samples where it is unrecorded or unspecified. Official Gazette texts are outside copyright under Article~31 of Turkish Law No.~5846, and documents under licenses that prohibit derivative works were not included.

\subsection{Ground truth}

The transcriptions were verified in two stages. They were first aligned line by line with the repaired PDF text layer and with word boxes from Apple Vision, and the review interface highlighted skipped lines and words that differed from these sources. Three annotators then compared all 488 pages with the images word by word. Tables and formulas were rendered next to the page crop and approved separately. Spelling and printing errors on the page are kept. Text inside figures is replaced by \texttt{<figure/>}, and illegible regions are marked with \texttt{[okunaksız]} (``illegible'').

\subsection{Normalization}

The reference and the model output pass through the same deterministic converter before they are compared. The converter removes bold and italic markup, heading levels, quotation mark styles and white space layout, and it brings Markdown, HTML and \LaTeX{} tables to a common grid. Equivalent notations are mapped to one form. For example, \texttt{\$O\_2\$} and \texttt{O<sub>2</sub>} are equal, and all standard math delimiters are treated alike. A subscript may be flattened to plain text, but a superscript may not, because this would turn $10^5$ into 105. Headers, footers and text inside figures are not scored. In handwriting, letter case is ignored except in formulas and for the \textit{İ/I} distinction.

Some differences are deliberately counted as errors. The decimal separator must match the image, so 4,5 and 4.5 are different. Circumflexes and the \textit{İ/I} distinction must be preserved. Correcting a spelling error that appears on the page is also an error.

\subsection{Unit tests}

We generate 115,116 tests from the references, and each test checks one fact (Table~\ref{tab:tests}). The first four families form the accuracy score defined in Section~\ref{sec:scoring}. Paragraph order and body coverage only contribute errors to the usability score. Table adjacency and formula equality are auxiliary, since tables and formulas enter the main score through TEDS and CDM.

The Turkish character tests cover words that contain \textit{ç, ğ, ı, ö, ş, ü}, \textit{İ/I} or a circumflexed vowel. Only words that the model has read are counted, and a diacritic that is not on the page also fails the test. The three subtypes (circumflex, capital \textit{İ/I}, other) have equal weight.

\begin{table}[t]
\centering
\caption{Unit test families of TurkishOCR-Bench.}
\label{tab:tests}
\small
\begin{tabularx}{\linewidth}{@{}l r >{\raggedright\arraybackslash}X@{}}
\toprule
Family & Tests & Passes if \\
\midrule
Text fragment & 14,639 & about 12 tokens around a name, number, code or rare word appear verbatim \\
Turkish character & 59,822 & a word with a Turkish letter is spelled as on the page \\
Number & 16,562 & a digit sequence matches, including separators and signs \\
Line-end hyphen & 1,501 & a word split at a line end is joined \\
\midrule
Paragraph order & 2,181 & two consecutive paragraphs keep their order \\
Body coverage & 13,954 & a chunk of about 12 tokens of the body is present \\
\midrule
Table adjacency & 5,711 & a cell has the right neighbors and headers \\
Formula equality & 258 & the KaTeX normal forms are identical \\
Gate & 488 & the output is not empty, truncated, looping or in a foreign script \\
\midrule
Total & 115,116 & \\
\bottomrule
\end{tabularx}
\end{table}

\subsection{Scoring}
\label{sec:scoring}

The main score, TOB-Score, is the mean of three components:
\begin{equation}
\text{TOB-Score} = \tfrac{1}{3}\left(\TextTR + \text{Table} + \text{Formula}\right).
\end{equation}
Text is evaluated on all 488 pages, tables on 118 pages from 98 documents, and formulas on 47 pages from 42 documents with 193 block formulas. Page scores are first averaged within each category. The category means are then averaged with weights proportional to $\sqrt{n}$, where $n$ is the number of pages in the category that contain the element. A category with two such pages therefore has some influence, but less than one with sixty. Formula-heavy articles make up 58\% of the formula component, and table-heavy articles 32\% of the table component.

A page fails the gate if the output is empty, truncated at the length limit, caught in a repetition loop or written in a foreign script, and it then receives zero in all three components. Models are scored only against the reference, so adding a model does not change the scores of the others.

\paragraph{Text.} The text component is the geometric mean of accuracy and usability:
\begin{equation}
\TextTR = \sqrt{\text{Accuracy} \times \text{Usability}} .
\end{equation}
Accuracy is the mean pass rate of the first four families in Table~\ref{tab:tests}. Usability is computed for each page as $2^{-p/5}$, where the penalty $p$ weights the errors on the page by severity:
\begin{equation}
p = \frac{100\,(5\,n_{\mathrm{crit}} + 2.5\,n_{\mathrm{tr}} + n_{\mathrm{maj}} + 0.1\,n_{\mathrm{min}})}{\text{words}+30}.
\end{equation}
The four counts are the critical, Turkish character, other major and minor errors defined in Table~\ref{tab:severity}. Changes to the negation suffix are detected with Zeyrek, a Python port of Zemberek \cite{akin2007zemberek}. Errors inside tables and block formulas are not counted here, because the other two components cover them.

\begin{table}[t]
\centering
\caption{Error classes of the usability score.}
\label{tab:severity}
\small
\begin{tabularx}{\linewidth}{@{}l r >{\raggedright\arraybackslash}X@{}}
\toprule
Class & Weight & Errors \\
\midrule
Critical & 5 & Wrong or missing number; word turned into a different word; negation suffix changed; three or more words missing or added; skipped passage; invented text; gate failure \\
Turkish character & 2.5 & Substitutions such as \textit{ı/i, ş/s, ğ/g, İ/I, â/a}; missing or added diacritic \\
Other major & 1 & One or two wrong letters; letter case; one or two words missing or added; reversed paragraphs; hyphen not joined; missing footnote mark \\
Minor & 0.1 & Punctuation or apostrophe only; case in an all-caps word \\
\bottomrule
\end{tabularx}
\end{table}

\begin{table*}[t]
\centering
\caption{Results on TurkishOCR-Bench. The best value in each column is in bold. \emph{Type} separates general-purpose VLMs from OCR models. For mixture-of-experts models the parameter column gives total / active parameters; Qwen3.8-flash-next also has a 51B n-gram table, DeepSeek-v4.1-flash a 196B memory table, and Indra OCR runs a 1M recognition model in a 7M pipeline. \emph{Wins} is the share of bootstrap resamples in which the model scores above the next one in the table. \emph{Clean} pages have no critical error and at most one major error per 100 words; \emph{unreliable} pages have at least one critical error.}
\label{tab:main}
\small
\setlength{\tabcolsep}{3.7pt}
\begin{tabular}{@{}r l l l r c r r r r r r@{}}
\toprule
 & Model & Type & Params & TOB & 95\% CI & Wins & \Ttr & Table & Formula & Clean & Unreliable \\
 & & & & & & (\%) & & (TEDS) & (CDM) & (\%) & (\%) \\
\midrule
1 & \href{https://openai.com/index/introducing-gpt-6-1-sol/}{GPT-6.1 Sol} & VLM & undisclosed & \textbf{96.2} & 95.5--96.9 & $\ge$90 & \textbf{92.5} & \textbf{96.6} & \textbf{99.6} & \textbf{71.9} & \textbf{18.3} \\
2 & \href{https://huggingface.co/google/gemma-4-31B}{Gemma-4-31B} & VLM & 31B & 92.2 & 90.9--93.3 & 59 & 87.1 & 92.2 & 97.3 & 51.6 & 30.2 \\
3 & \href{https://huggingface.co/Qwen/Qwen3.8-Flash-Next}{Qwen3.8-flash-next} & VLM & 125B / 6B & 92.0 & 90.7--93.2 & 93 & 83.0 & 94.1 & 98.9 & 42.6 & 32.7 \\
4 & MoganOCR-TR (ours) & OCR & 2B & 89.9 & 87.1--92.2 & 67 & 89.4 & 82.5 & 97.8 & 65.8 & 26.8 \\
5 & \href{https://huggingface.co/deepseek-ai/DeepSeek-V4.1-Flash}{DeepSeek-v4.1-flash} & VLM & 552B / 8--16B & 89.2 & 86.4--91.3 & $\ge$90 & 82.9 & 87.6 & 97.1 & 52.6 & 32.7 \\
6 & \href{https://docs.mistral.ai/models/mistral-large-4-0}{Mistral Large 4} & VLM & 1.05T / 52B & 86.4 & 84.2--88.0 & 88 & 71.6 & 91.4 & 96.2 & 19.3 & 62.6 \\
7 & \href{https://mimo.mi.com/models/en-US/mimo-v2.6-pro}{MiMo-v2.6-pro} & VLM & 1.02T / 42B & 84.7 & 82.6--86.7 & 69 & 69.3 & 86.2 & 98.7 & 24.5 & 57.9 \\
8 & Qwen3.5-9B \cite{qwen2026qwen35} & VLM & 9B & 83.9 & 81.1--86.4 & 73 & 69.5 & 85.1 & 97.1 & 19.7 & 54.6 \\
9 & dots.ocr \cite{dotsocr2025} & OCR & 2.9B & 82.2 & 76.8--86.8 & 60 & 75.3 & 80.9 & 90.2 & 42.8 & 42.2 \\
10 & OngunOCR & OCR & 0.9B & 81.2 & 78.5--83.9 & $\ge$90 & 78.3 & 69.3 & 96.1 & 44.5 & 39.3 \\
11 & \href{https://huggingface.co/nvidia/NVIDIA-Nemotron-3.5-Super-VL-120B-A12B-BF16}{Nemotron 3.5 Super VL} & VLM & 120B / 12B & 72.2 & 68.3--75.4 & 67 & 38.7 & 85.4 & 92.4 & 3.7 & 81.9 \\
12 & PaddleOCR-VL-1.6 \cite{paddleocrvl16} & OCR & 0.9B & 71.3 & 68.5--73.9 & $\ge$90 & 44.8 & 73.6 & 95.6 & 3.9 & 74.4 \\
13 & \href{https://huggingface.co/MiniMaxAI/MiniMax-M3.1-Flash}{MiniMax M3.1 Flash} & VLM & 428B / 23B & 65.4 & 61.4--68.7 & 67 & 37.5 & 79.5 & 79.1 & 6.6 & 85.0 \\
14 & DeepSeek-OCR 2 \cite{deepseekocr2} & OCR & 3B / 0.5B & 64.5 & 60.7--68.1 & $\ge$90 & 55.2 & 53.7 & 84.8 & 15.0 & 71.4 \\
15 & GLM-OCR \cite{glmocr2026} & OCR & 0.9B & 59.9 & 56.7--63.8 & $\ge$90 & 29.3 & 56.1 & 94.2 & 1.3 & 73.9 \\
16 & Qwen3-VL-30B \cite{bai2025qwen3vl} & VLM & 30B / 3B & 53.8 & 47.4--60.5 & 80 & 52.7 & 49.0 & 59.7 & 11.8 & 61.4 \\
17 & Qwen3.5-2B \cite{qwen2026qwen35} & VLM & 2B & 51.0 & 45.4--56.1 & 64 & 36.7 & 50.7 & 65.6 & 1.6 & 85.6 \\
18 & \href{https://huggingface.co/datalab-to/indra-ocr}{Indra OCR} & OCR & 1M (7M) & 49.4 & 45.2--53.8 & -- & 55.6 & 53.8 & 38.9 & 14.3 & 64.3 \\
\bottomrule
\end{tabular}
\end{table*}

The weights 5, 1 and 0.1 are taken from the WMT MQM scheme \cite{freitag2021experts}. The weight for Turkish characters is derived from our error data. In 41\% of these errors the result is another valid word, which we treat as a critical error (weight 5), and in the remaining 59\% it is not a word (weight 1). The expected weight is $0.41 \times 5 + 0.59 \times 1 = 2.64$, and we use the slightly lower value of 2.5 to avoid over-penalization. The constant 30 prevents a single error from reducing the score of a very short page to almost zero. With these values, one critical error halves the score of a page with 70 words.

\paragraph{Tables.} Tables are converted to grids in which merged cells are expanded, so the way a merge is written does not affect the score. Each reference table is matched to an output table with the Hungarian method \cite{kuhn1955hungarian}, maximizing the number of exactly correct cells. Unmatched tables receive zero, and matched pairs are scored with TEDS \cite{zhong2020image}. Tables in headers and footers are excluded, as are five pages on which encoding the content as a table is optional.

\paragraph{Formulas.} As in OmniDocBench, only block formulas are scored, and inline formulas are evaluated as text. A formula that equals the reference after KaTeX normalization receives the full score. Otherwise it is matched to the formulas in the output with the Hungarian method and scored with CDM F1 \cite{wang2025cdm} in the UniMERNet implementation \cite{wang2024unimernet}. If the model wrote no \LaTeX{} or the expression does not compile, normalized edit similarity is given as partial credit. Of the 3,474 formula-model pairs, 2,245 were exact matches, 935 were scored with CDM, 140 with edit similarity, and 154 were on pages that failed the gate.

\section{Experiments}

\subsection{Models and protocol}

\begin{table*}[t]
\centering
\caption{Details of the text component, in the order of Table~\ref{tab:main}. The four columns after \emph{Usability} are the pass rates (\%) that make up the accuracy score. \emph{Gate} is the number of failed pages out of 488. The last three columns are error rates (\%) on Turkish characters and are not part of the main score: dropped diacritics (\textit{ş} read as \textit{s}), added diacritics (\textit{s} read as \textit{ş}), and \textit{İ/I} confusion. The best value in each column is in bold.}
\label{tab:text}
\small
\setlength{\tabcolsep}{5pt}
\begin{tabular}{@{}l r r r r r r r r r r r@{}}
\toprule
 & Accu- & Usa- & Text & Turkish & Num- & Hy- & Cover- & & Dropped & Added & \textit{İ/I} \\
Model & racy & bility & fragment & character & ber & phen & age & Gate & diacritic & diacritic & error \\
\midrule
GPT-6.1 Sol & \textbf{97.0} & \textbf{88.2} & \textbf{94.8} & 96.9 & \textbf{99.0} & \textbf{97.2} & \textbf{99.7} & \textbf{0} & 0.27 & 0.04 & 0.15 \\
Gemma-4-31B & 95.0 & 79.9 & 90.2 & 96.8 & 98.3 & 94.5 & 99.6 & \textbf{0} & 0.49 & 0.04 & 0.51 \\
Qwen3.8-flash-next & 92.1 & 74.8 & 87.1 & 92.4 & 97.9 & 91.2 & 99.0 & 4 & 0.60 & 0.07 & 0.37 \\
MoganOCR-TR (ours) & 94.2 & 84.9 & 92.5 & \textbf{97.6} & 97.8 & 88.7 & 99.3 & 2 & \textbf{0.26} & 0.03 & \textbf{0.13} \\
DeepSeek-v4.1-flash & 91.3 & 75.3 & 86.7 & 93.4 & 95.1 & 89.8 & 97.4 & 14 & 0.34 & 0.08 & 0.26 \\
Mistral Large 4 & 88.8 & 57.7 & 78.1 & 89.4 & 97.0 & 90.6 & 97.1 & 6 & 0.65 & 0.17 & 0.52 \\
MiMo-v2.6-pro & 84.5 & 56.9 & 75.4 & 86.4 & 92.0 & 84.3 & 94.5 & 16 & 1.43 & 0.09 & 0.70 \\
Qwen3.5-9B & 81.6 & 59.2 & 76.6 & 87.3 & 95.0 & 67.4 & 97.6 & 7 & 1.18 & 0.10 & 0.68 \\
dots.ocr & 85.7 & 66.3 & 82.0 & 92.8 & 89.7 & 78.2 & 93.3 & 9 & 3.09 & 0.03 & 1.13 \\
OngunOCR & 89.0 & 68.8 & 85.7 & 93.8 & 95.1 & 81.3 & 98.4 & 1 & 0.72 & 0.06 & 0.39 \\
Nemotron 3.5 Super VL & 67.9 & 22.1 & 48.5 & 77.5 & 94.5 & 51.2 & 95.3 & 7 & 2.97 & 0.26 & 1.92 \\
PaddleOCR-VL-1.6 & 70.9 & 28.3 & 57.0 & 76.1 & 83.3 & 67.0 & 90.1 & 14 & 6.28 & 0.04 & 4.79 \\
MiniMax M3.1 Flash & 68.3 & 20.6 & 46.4 & 79.2 & 85.0 & 62.5 & 85.1 & 12 & 2.45 & 0.26 & 0.82 \\
DeepSeek-OCR 2 & 71.9 & 42.3 & 64.6 & 87.2 & 84.8 & 51.0 & 87.6 & 28 & 1.39 & 0.12 & 0.55 \\
GLM-OCR & 67.3 & 12.7 & 45.3 & 69.2 & 88.2 & 66.6 & 93.7 & 11 & 12.06 & 0.04 & 8.92 \\
Qwen3-VL-30B & 63.9 & 43.5 & 59.2 & 71.2 & 75.4 & 50.0 & 79.4 & 102 & 1.70 & 0.10 & 0.96 \\
Qwen3.5-2B & 59.9 & 22.5 & 46.9 & 71.8 & 75.9 & 45.1 & 76.8 & 69 & 3.96 & 0.09 & 1.70 \\
Indra OCR & 75.7 & 40.8 & 68.0 & 76.6 & 89.3 & 69.0 & 89.6 & 8 & 7.67 & \textbf{0.01} & 4.29 \\
\bottomrule
\end{tabular}
\end{table*}

We evaluate 18 models: one closed general-purpose VLM, ten open general-purpose VLMs with 2B to about 1T parameters, and seven OCR models (Table~\ref{tab:main}). OngunOCR is a Turkish fine-tune of PaddleOCR-VL-1.5 \cite{cui2026paddleocrvl15}. Indra OCR is a small pipeline that runs on a CPU.

The general-purpose models received a common prompt. It asks for a verbatim transcription with HTML tables and \LaTeX{} formulas, and it tells the model not to correct spelling errors or complete missing parentheses and to mark illegible regions. They ran at temperature 0 with reasoning disabled. OCR models that have a fixed prompt and pipeline were run with their own. Every model received the same image, in most cases an A4 page of 1654$\times$2339 pixels, and its own processor or API decided whether to downscale it. MiniMax M3.1 Flash returned empty output for 10 pages, GLM-OCR for 2 and Indra OCR for 1, and these pages count as gate failures. Confidence intervals are computed with a stratified bootstrap over documents with 1,000 resamples \cite{efron1993bootstrap}.

\subsection{Main results}

GPT-6.1 Sol leads on all three components. Gemma-4-31B and Qwen3.8-flash-next follow with 92.2 and 92.0 and cannot be separated, since Gemma-4-31B is ahead in only 59\% of the resamples. MoganOCR-TR is fourth with 89.9 and first among the OCR models. It is close to DeepSeek-v4.1-flash (89.2), which it beats in 67\% of the resamples, and behind Qwen3.8-flash-next, which is ahead in 93\%. On text it ranks second with 89.4, and 65.8\% of its pages are clean, compared with 71.9\% for GPT-6.1 Sol. With 2B parameters it also scores above Mistral Large 4 (1.05T parameters, 86.4) and MiMo-v2.6-pro (1.02T, 84.7).

Fine-tuning improved the base model on every component. Qwen3.5-2B scores 36.7 on text, 50.7 on tables and 65.6 on formulas, and MoganOCR-TR scores 89.4, 82.5 and 97.8. The share of clean pages increases from 1.6\% to 65.8\%, and the number of pages that fail the gate falls from 69 to 2.

A high formula score does not imply that a model reads Turkish well. Nemotron 3.5 Super VL, PaddleOCR-VL-1.6 and GLM-OCR score between 92.4 and 95.6 on formulas, but only 38.7, 44.8 and 29.3 on text, and fewer than 4\% of their pages are clean.

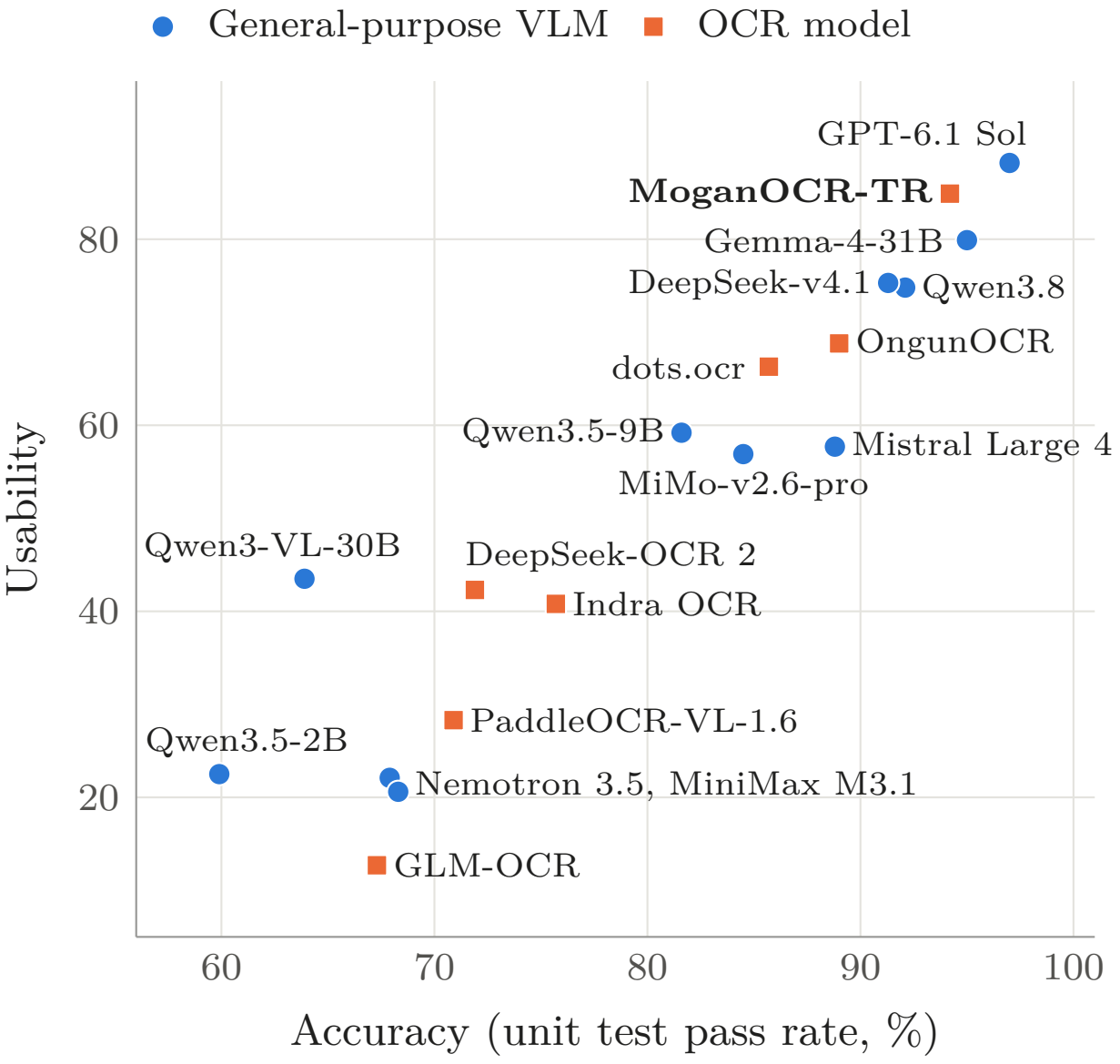
\begin{figure}[t]
\centering
\begin{tikzpicture}
\begin{axis}[
  width=\linewidth, height=7.8cm,
  xmin=56, xmax=101, ymin=5, ymax=97,
  xtick={60,70,80,90,100}, ytick={20,40,60,80},
  xlabel={Accuracy (unit test pass rate, \%)}, ylabel={Usability},
  axis x line*=bottom, axis y line*=left,
  axis line style={draw=inksoft!60, line width=0.4pt}, tick style={draw=none},
  tick label style={font=\footnotesize, color=inksoft}, label style={font=\small, color=ink},
  xmajorgrids=true, ymajorgrids=true, grid style={draw=gridgray, line width=0.4pt},
  legend style={draw=none, fill=none, font=\footnotesize, text=ink, at={(0.0,1.02)}, anchor=south west, legend columns=2, column sep=5pt, legend cell align=left},
  clip=false,
  every node near coord/.append style={font=\scriptsize}
]
\addplot[only marks, mark=*, mark size=2.3pt, mark options={fill=general, draw=white, line width=0.4pt}] coordinates {
 (97.0,88.2) (95.0,79.9) (92.1,74.8) (91.3,75.3) (88.8,57.7) (84.5,56.9) (81.6,59.2) (67.9,22.1) (68.3,20.6) (63.9,43.5) (59.9,22.5)};
\addlegendentry{General-purpose VLM}
\addplot[only marks, mark=square*, mark size=2.1pt, mark options={fill=ocr, draw=white, line width=0.4pt}] coordinates {
 (94.2,84.9) (85.7,66.3) (89.0,68.8) (70.9,28.3) (71.9,42.3) (67.3,12.7) (75.7,40.8)};
\addlegendentry{OCR model}
\begin{scope}[every node/.style={font=\scriptsize, text=ink, inner sep=3.2pt}]
\node[anchor=south east] at (axis cs:98.6,88.4) {GPT-6.1 Sol};
\node[anchor=east] at (axis cs:94.2,84.9) {\textbf{MoganOCR-TR}};
\node[anchor=east] at (axis cs:94.7,79.9) {Gemma-4-31B};
\node[anchor=west] at (axis cs:92.1,74.6) {Qwen3.8};
\node[anchor=east] at (axis cs:91.3,75.1) {DeepSeek-v4.1};
\node[anchor=west] at (axis cs:89.0,68.8) {OngunOCR};
\node[anchor=east] at (axis cs:85.4,66.3) {dots.ocr};
\node[anchor=east] at (axis cs:81.6,59.2) {Qwen3.5-9B};
\node[anchor=north] at (axis cs:84.5,56.9) {MiMo-v2.6-pro};
\node[anchor=west] at (axis cs:88.8,57.7) {Mistral Large 4};
\node[anchor=south] at (axis cs:62.4,43.5) {Qwen3-VL-30B};
\node[anchor=south west, inner xsep=0pt] at (axis cs:71.4,42.5) {DeepSeek-OCR 2};
\node[anchor=west] at (axis cs:75.7,40.8) {Indra OCR};
\node[anchor=west] at (axis cs:70.9,28.3) {PaddleOCR-VL-1.6};
\node[anchor=west] at (axis cs:68.3,21.2) {Nemotron 3.5, MiniMax M3.1};
\node[anchor=west] at (axis cs:67.3,12.7) {GLM-OCR};
\node[anchor=south] at (axis cs:61.2,22.5) {Qwen3.5-2B};
\end{scope}
\end{axis}
\end{tikzpicture}
\caption{Accuracy and usability of the 18 models. Several models with medium or high accuracy drop sharply in usability.}
\label{fig:scatter}
\end{figure}

\subsection{Text and Turkish characters}
\label{sec:text}

\begin{table}[t]
\centering
\caption{MoganOCR-TR with two limits on the size of the input image and the same weights. All other results in the paper use 4M pixels.}
\label{tab:resolution}
\small
\begin{tabular}{@{}l r r r@{}}
\toprule
 & 1M & 4M & Change \\
\midrule
TOB-Score & 88.0 & 89.9 & $+$1.9 \\
\Ttr & 83.6 & 89.4 & $+$5.8 \\
\quad Accuracy & 91.9 & 94.2 & $+$2.3 \\
\quad Usability & 76.1 & 84.9 & $+$8.8 \\
Table (TEDS) & 84.4 & 82.5 & $-$1.9 \\
Formula (CDM) & 96.0 & 97.8 & $+$1.8 \\
Exact formulas (of 193) & 101 & 149 & $+$48 \\
Clean pages (\%) & 51.3 & 65.8 & $+$14.5 \\
Gate failures & 0 & 2 & $+$2 \\
\bottomrule
\end{tabular}
\end{table}

Accuracy and usability can differ widely (Figure~\ref{fig:scatter}). Mistral Large 4 passes 88.8\% of the unit tests, but its usability is 57.7 and 62.6\% of its pages contain at least one critical error. A few critical errors per page are enough to lower usability quickly. The usability of MoganOCR-TR is 84.9, second to GPT-6.1 Sol with 88.2. Usability also separates the models most clearly: its median over the 18 models is 57.3 and no model reaches 90, while the median of the formula component is 95.9.

Table~\ref{tab:text} breaks the text component down. MoganOCR-TR has the highest pass rate on Turkish characters (97.6\%). It also has the lowest rates of dropped diacritics (0.26\%) and \textit{İ/I} confusion (0.13\%), slightly below GPT-6.1 Sol (0.27\% and 0.15\%). Its base model has 3.96\% and 1.70\%. The typical error of the open models is a dropped diacritic, with rates of up to 12.06\% for GLM-OCR.

\subsection{Formulas}

CDM is close to its ceiling, with 13 of the 18 models above 90. The number of exact matches separates the models better. GPT-6.1 Sol reproduces 184 of the 193 block formulas exactly, OngunOCR 160 and PaddleOCR-VL-1.6 155. MoganOCR-TR and MiMo-v2.6-pro have 149 exact matches each, and Qwen3.5-2B has 94.

\subsection{Input resolution}
\label{sec:resolution}

MoganOCR-TR was trained on images of about 1M pixels, which shrinks an A4 page to roughly half its size along each side. We ran the same weights with a limit of 1M and of 4M pixels (Table~\ref{tab:resolution}). The higher limit raises the overall score from 88.0 to 89.9 and usability from 76.1 to 84.9. The improvement comes mainly from marks that are only a few pixels wide, such as the case of subscripts ($V_t$ read as $V_T$), Turkish letters in subscripts, exponent signs and diacritics. At 4M pixels, 57 additional formulas match exactly and 9 are lost. Usability improves most on academic articles ($+20$) and old Official Gazette pages ($+14$) and does not change on handwriting, slides and receipts.

Old scanned tables become worse. In the old Official Gazette category, TEDS falls from 79.7 to 69.6. In addition, one old scanned publication and one formula-heavy page end in repetition loops despite a repetition penalty. The model was not trained at this resolution, which probably explains these failures.

\subsection{Reliability of the ranking}

The 95\% confidence intervals are about $\pm$1 point for the best models and $\pm$3 to 6 points for the lower ranks. The standard error is 0.6 to 1.5 points for text and 0.8 to 4.1 for tables. It is 0.2 to 7.3 points for formulas, which come from only 42 documents. For 10 of the 17 neighboring pairs in Table~\ref{tab:main}, the higher model wins in fewer than 90\% of the resamples, and we do not consider these pairs separated.

With equal category weights instead of $\sqrt{n}$, the overall score of most models changes by less than one point. The largest changes are for Indra OCR (49.4 to 45.2), GLM-OCR (59.9 to 55.9) and dots.ocr (82.2 to 79.5). MoganOCR-TR changes only slightly, from 89.9 to 89.2.

\section{Limitations}

The benchmark pages were chosen because models struggle with them. The scores compare models with each other and do not predict accuracy on ordinary Turkish documents.

Each component is one third of the overall score, although text is measured on 488 pages, tables on 118 and formulas on 47. A model with weak Turkish text can therefore still reach a moderate overall score, and the components should always be reported with it. CDM is also lenient toward some structural errors, for example a square root that extends over one term too many. Most formulas that fail the exact match still receive 0.9 or more. Some test groups are very small: the circumflex tests rest on only 2 to 7 samples in the receipt, slide, formula-heavy and handwriting categories.

The conditions were not identical for all models. The general-purpose models were told not to correct the text on the page, while OCR models with a fixed prompt were not. Each model also used its default image resolution, as in OmniDocBench and olmOCR-Bench, so the scores partly reflect this setting.

MoganOCR-TR generates at most 8,000 tokens, which may not be enough for very dense newspaper or A3 pages. Part of its training data was labeled by other VLMs, and some label noise probably remains after filtering.

Finally, MoganOCR-TR was developed by the authors of the benchmark. We checked the training set for leakage, applied the same scoring code to all models, and released the raw outputs of all 18 models so that the comparison can be verified.

\section{Conclusion}

We presented MoganOCR-TR, a 2B-parameter OCR model for Turkish documents, and TurkishOCR-Bench, a benchmark of 488 difficult Turkish pages. Fine-tuning on mostly Turkish data raised the score of the base model from 51.0 to 89.9, and on Turkish text only GPT-6.1 Sol scores higher. Several large multilingual models score highly on tables and formulas but still lose heavily on Turkish characters and page usability.

\paragraph{Availability.} The model weights, the 488 page images, the reference transcriptions, word boxes, license records, unit tests, raw outputs of the 18 models and all evaluation tools are publicly released. The CDM results of all models are provided as a cache, so the result tables can be reproduced without a \TeX{} installation.

\end{document}